\documentclass[letterpaper]{article} 
\usepackage{aaai2027}  
\usepackage[hyphens]{url}  
\usepackage{graphicx} 
\usepackage{natbib}  
\usepackage{caption} 
\usepackage{algorithm}
\usepackage{algorithmic}
\usepackage{pifont}
\newcommand{\cmark}{\ding{51}}
\newcommand{\xmark}{\ding{55}}
\usepackage{newfloat}
\usepackage{listings}
\DeclareCaptionStyle{ruled}{labelfont=normalfont,labelsep=colon,strut=off}
\floatstyle{ruled}
\newfloat{listing}{tb}{lst}{}
\floatname{listing}{Listing}

\usepackage{booktabs}
\usepackage[table]{xcolor}
\definecolor{mygray}{HTML}{F0F0F0}

\usepackage{tabularx}
\usepackage{multirow}
\usepackage{makecell}
\usepackage{pifont}

\title{DriveSink: Visual Token Compression with Attention-Sink Compensation for Driving MLLMs}

\author{
    Qianlong Yang\textsuperscript{\rm 1},
    Xiaozhen Qiao\textsuperscript{\rm 2},
    Ziheng Jiao\textsuperscript{\rm 5},
    Yanlun Peng\textsuperscript{\rm 1},
    Qian Zhou\textsuperscript{\rm 1,3},\\
    Hongyuan Zhang\textsuperscript{\rm 4}\corresponding,
    Xianda Guo\textsuperscript{\rm 3}\corresponding
}
\affiliations{
    \textsuperscript{\rm 1}Great Wall Motor \space\space\space\space\space\space\space
    \textsuperscript{\rm 2}University of Science and Technology of China\\
    \textsuperscript{\rm 3}Wuhan University \space\space\space\space
    \textsuperscript{\rm 4}The University of Hong Kong \space\space\space\space
    \textsuperscript{\rm 5}Shanghai Artificial Intelligence Laboratory\\
    yangq404@163.com,
    xianda\_guo@163.com
}

\begin{document}

\maketitle

\begin{abstract}

Autonomous-driving MLLMs take long videos from multiple high-resolution cameras as visual input. These inputs are encoded into extensive visual-token sequences that substantially increase computational cost and inference latency. Existing methods reduce this overhead by retaining only highly ranked tokens and discarding the remainder. Yet the discarded tokens may collectively encode complementary scene context that remains valuable for driving-related reasoning. Motivated by this observation, we propose DriveSink, a visual token compression framework that separates token selection from information compensation. DriveSink first derives a unified relevance score from token utility and view-wise scene importance. Guided by this score, the compression branch retains diverse and task-relevant visual evidence, while the attention-sink branch summarizes the remaining information into the BOS attention sink. This independent design preserves broader scene information under aggressive token reduction. Experiments on four driving benchmarks show that DriveSink maintains robust performance with only 10\%--25\% of visual tokens and achieves up to a $3.19\times$ prefill speedup with negligible additional overhead. The code is available at \url{https://github.com/msls38/DriveSink}.

\end{abstract}


\begin{figure}[t]
  \centering
  \includegraphics[width=\columnwidth]{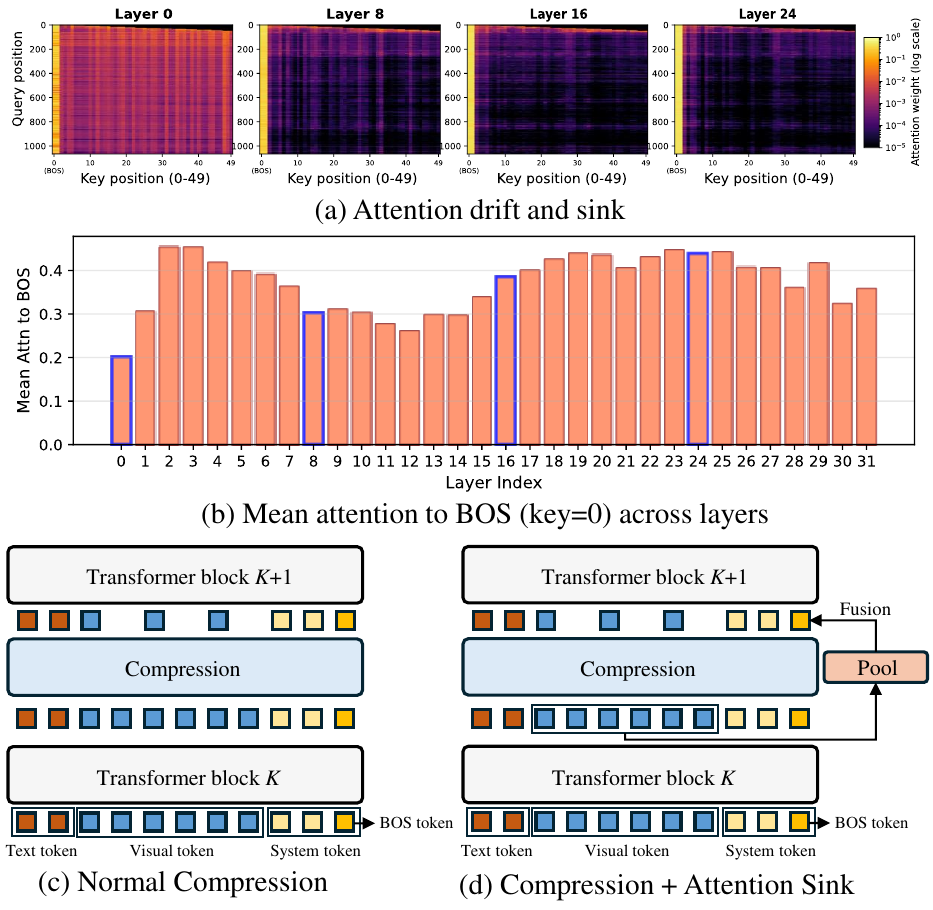}
  \caption{Motivating observation for DriveSink. The BOS token consistently attracts attention despite encoding little visual information. DriveSink repurposes it as a compact carrier of visual context under aggressive compression.}
  \label{fig:teaser}
\end{figure}

\section{Introduction}

Vision-Language Models (VLMs) \cite{bordes2024introduction,li2024llava,team2025kimi,team2026qwen3,yin_grpose,zhu2025viewmask,jiang2025multimodal,qiao2026bidirectional,qiao2025class} have been extensively explored in autonomous driving \cite{zhou2024vision,wang2025omnidrive,wei2026monocular,mao2023gpt,zheng2024GenadGenerative,ye2026planner} and have demonstrated considerable potential. To achieve comprehensive perception of the surrounding environment, however, VLM-based autonomous driving systems typically process image or video inputs captured by multiple cameras. Such high-resolution, multi-view visual inputs \cite{caesar2020nuscenes,ishaq2025drivelmm,ding2024holistic,fruhwirth2026stsbench,sima2024drivelm,guo2025AdjacentView,guo2025Surds} produce excessively long visual-token sequences, resulting in substantial computational overhead and increased inference latency \cite{zhang2024sparsevlm}. Consequently, existing VLM-based approaches often struggle to satisfy the stringent real-time requirements of autonomous driving systems.

To improve model inference efficiency, visual token pruning \cite{hu2024illava,wu2026vlm,chen2024image,liu2025laco,dhouib2025pact,li2026reconstruction} has emerged as an effective strategy for reducing redundant computation and accelerating inference. Despite the preliminary progress made in visual token pruning for multi-view autonomous driving, existing approaches still exhibit several limitations. First, most existing pruning strategies \cite{xiong2026prune2drive,yang2026mvpruner,lin2025boosting} are primarily designed for multi-view image inputs, with limited consideration of temporal information in multi-view videos or the time-varying contributions of different camera views. Second, from a practical driving perspective, discarding information from certain views may have little impact on specific tasks \cite{busch2024improved}. However, such fixed or static view-discarding strategies are ill-suited to continuously evolving real-time driving environments \cite{liu2024revisiting} and may lead to the loss of safety-critical information. Finally, although existing pruning methods can preserve informative visual content to some extent, their ability to identify and retain essential information often degrades substantially under aggressive pruning. Consequently, they struggle to simultaneously achieve high compression ratios and reliable driving decisions.

In our study, we further observe that the beginning of sequence (BOS) token consistently receives substantial attention during inference, as shown in Figure~\ref{fig:teaser} (a) and (b). This behavior indicates that the BOS token naturally serves as a persistent attention sink across decoder layers. However, its representation contains little explicit visual-semantic information. A large amount of attention is therefore allocated to a token whose visual capacity remains largely underutilized. This mismatch motivates us to repurpose the BOS token as a compact carrier of complementary scene context. Under aggressive token compression, such a carrier can preserve information that may not be fully represented by the retained visual tokens and provide additional visual evidence for subsequent reasoning.

Building on this observation, we propose DriveSink for efficient autonomous driving MLLMs. To the best of our knowledge, DriveSink is the first framework to integrate BOS-based visual information injection with visual token compression for autonomous driving, decoupling token selection from information compensation. Rather than discarding all low-score tokens, DriveSink summarizes their complementary visual information through a dedicated compensation branch. Specifically, it estimates a shared token score by combining attention-based utility with view-level scene relevance. The Attention-Sink branch aggregates a low-score token subset, which we term background tokens, and injects the resulting summary into the BOS attention sink. Meanwhile, the compression branch applies attention-calibrated diversity sampling to retain informative and non-redundant visual tokens. The enhanced BOS token and selected visual tokens are forwarded to the remaining decoder layers. This decoupled design reduces visual redundancy while preserving complementary scene context under aggressive compression.

Our contributions are summarized as follows:

\begin{itemize}
    \item We introduce DriveSink as a visual token compression framework for autonomous driving MLLMs. To the best of our knowledge, it is the first to decouple attention-sink compensation from retained-token selection.
    \item We propose an attention-sink visual compensation mechanism that
    summarizes background visual tokens and injects their complementary
    information into the BOS attention sink at the compression layer.
    \item We design an attention-calibrated diversity compression strategy
    for multi-view visual inputs that preserves informative and non-redundant
    visual tokens, enabling efficient inference while maintaining strong performance across multiple driving benchmarks.
    \item Experiments on four driving benchmarks show that DriveSink maintains
    strong performance with only 10\%--25\% of visual tokens and achieves up
    to a $3.19\times$ prefill speedup with negligible sink overhead.
\end{itemize}

\section{Related Work}
\subsection{Token Pruning for VLMs}
Visual token pruning \cite{hu2024illava,wu2026vlm,chen2024image,liu2025laco,dhouib2025pact,alvar2025divprune,zhang2025beyond,chen2026otprune} has become an important approach for reducing the quadratic computational cost of Transformer-based vision-language models. Existing methods mainly rely on attention scores \cite{chen2024image,xing2024pyramiddrop,zhang2024sparsevlm} to remove less important tokens or on token similarity \cite{alvar2025divprune,bolya2022token,wen2025stop} to merge redundant features and preserve visual diversity. However, most are designed for single-image inputs and do not fully address the multi-view, temporal, and safety-critical nature of autonomous driving, where relevant visual evidence may be distributed across cameras and frames. This makes identifying and preserving task-relevant tokens particularly challenging. Although Prune2Drive \cite{xiong2026prune2drive}, MVPrune \cite{yang2026mvpruner}, and STPrune \cite{sha2026st} specifically target driving scenarios, their performance often degrades at low token-retention ratios, limiting the balance between inference efficiency and reliable decision-making. Therefore, effective visual token compression must reduce computational redundancy while preserving potentially safety-critical information under aggressive pruning.

\subsection{Attention Sink in VLMs}
Attention Sink \cite{su2026attention,fu2026attention,sun2026spike,an2025systematic} refers to the phenomenon in which Transformers consistently assign disproportionately high attention to a small number of tokens with limited semantic content. In autoregressive models, the beginning-of-sequence (BOS) token often acts as a stable attention sink \cite{sun2026spike,liu2026sinktrack}: as generation progresses, attention to the initial visual inputs and instructions gradually decreases, while the BOS token continues to receive strong attention across different decoding steps and network layers. This behavior has been observed in both language models and vision-language models, indicating that the BOS token, despite carrying little task-specific information, can serve as a stable attention anchor. Inspired by Sinktrack \cite{liu2026sinktrack}, which converts this passive sink into an active information carrier by injecting key contextual information into the BOS representation, we use the BOS attention sink as an independent compensation branch alongside visual token compression for multi-view autonomous driving. Specifically, visual context is aggregated and injected into the BOS token, enabling it to function as a global visual anchor that preserves access to important initial information, complements the pruned visual tokens, and alleviates performance degradation under aggressive compression and low token-retention ratios.

\section{Method}

\begin{figure*}[t]
  \centering
  \includegraphics[width=\textwidth]{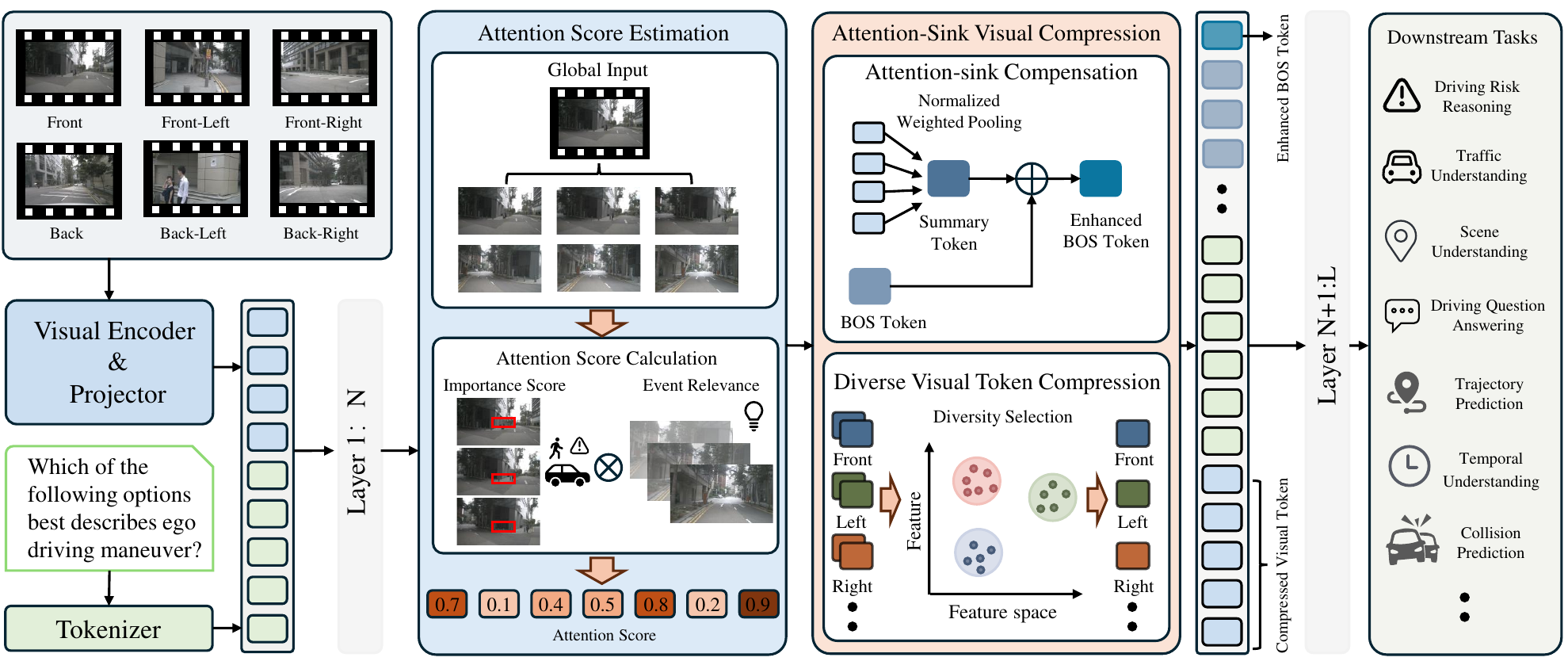}
  \caption{Overview of the DriveSink pipeline. DriveSink first estimates attention scores at the compression layer. The Attention-Sink branch aggregates low-score background tokens and injects their summarized information into BOS, while the compression branch selects informative and diverse visual tokens for efficient decoding.}
  \label{fig:pipeline}
\end{figure*}

\subsection{Method Overview}
Given a multi-view driving input, the visual encoder and projector produce
a sequence of visual tokens $V=\{v_i\}_{i=1}^{N}$, which are concatenated
with language tokens and processed by the LLM. Keeping all visual tokens
through every decoder layer is computationally expensive, yet directly
excluding low-score tokens can remove visual evidence that remains useful
for downstream reasoning. DriveSink addresses this tension with two
independent operations that only share the same attention score. The
Attention-Sink branch uses low-score visual tokens as background tokens and
transfers their summarized information into the BOS attention sink. The
compression branch separately selects visual tokens through
attention-calibrated diversity sampling for subsequent decoder layers. The
former preserves
complementary background information, while the latter delivers the
efficiency gain. Figure~\ref{fig:pipeline}
illustrates the overall pipeline, and Algorithm~\ref{alg:drivesink}
summarizes the complete procedure.

\begin{algorithm}[t]
\caption{DriveSink Visual Token Compression}
\label{alg:drivesink}
\begin{algorithmic}[1]
\STATE \textbf{Input:} Visual token states
$\mathcal{V}^K=\{v_i^K\}_{i=1}^{N}$ at the shared pruning/Sink layer $K$;
BOS state $h_{\mathrm{BOS}}^K$; non-visual special-token states $S$;
instruction-token states $I_{\mathrm{text}}$; total decoder layers $L$;
retention ratio $r$; fusion strength $\lambda$; pooling temperature $\tau$
\STATE \textbf{Output:} Compressed input sequence for decoder layers
$K+1$ through $L$

\STATE Compute the attention-score collection
$I=\{I_i\}_{i=1}^{N}$ using Eq.~\ref{eq:adts_score_sink}. Set the retention budget $k=\lceil Nr\rceil$
\STATE The following two branches independently process the complete visual
token set $\mathcal{V}^K$ and only reuse the same attention scores $I$

\STATE \textbf{Attention-Sink branch:} let
$\mathcal{V}_{\mathrm{high}}$ be the $k$ visual tokens with the largest
scores in $I$, and set
$\mathcal{V}_{\mathrm{bg}}=\mathcal{V}^K\setminus
\mathcal{V}_{\mathrm{high}}$
\STATE For each $v_i^K\in\mathcal{V}_{\mathrm{bg}}$, normalize $I_i$ and
compute $w_i$ using Eqs.~\ref{eq:bg_score_norm}--\ref{eq:bg_weight}
\STATE Compute the background summary
$z_{\mathrm{drive}}=
\sum_{i:\,v_i^K\in\mathcal{V}_{\mathrm{bg}}}w_i v_i^K$
\STATE Normalize $z_{\mathrm{drive}}$ and inject it into
$h_{\mathrm{BOS}}^K$ using Eq.~\ref{eq:bos_injection}, obtaining
$\widetilde{h}_{\mathrm{BOS}}^K$ (Enhanced BOS state)

\STATE \textbf{Compression branch} starting from the complete
$\mathcal{V}^K$, apply attention-calibrated diversity selection using $I$
and Eqs.~\ref{eq:ic_fps_distance}--\ref{eq:ic_fps_update} to obtain
$\mathcal{V}_{\mathrm{keep}}\subseteq\mathcal{V}^K$ with
$|\mathcal{V}_{\mathrm{keep}}|=k$, without using
$\mathcal{V}_{\mathrm{high}}$ or $\mathcal{V}_{\mathrm{bg}}$
\STATE Pass
$[\widetilde{h}_{\mathrm{BOS}}^K,S,\mathcal{V}_{\mathrm{keep}},I_{\mathrm{text}}]$
to layers $K+1$ through $L$

\end{algorithmic}
\end{algorithm}

\subsection{Attention Score Estimation}
At the designated compression layer $K$, let
$\mathcal{V}^K=\{v_1^K,v_2^K,\ldots,v_N^K\}$ denote the visual token states.
We compute an attention score that combines attention-based token
utility with scene-level relevance. For a multi-view video input, we organize
visual tokens according to their camera view and time step. Let $\mathcal{V}_{t,c}$
denote the \emph{view-frame token group} associated with camera $c$ at time
step $t$, and let $N_{t,c} = \left|\mathcal{V}_{t,c}\right|$. For each token $i \in \mathcal{V}_{t,c}$, let
$q_i$ and $k_i$ denote its projected query and key states at the compression
layer. We compute a group-level query by averaging query states within the
corresponding view-frame token group:
\begin{equation}
q_{\mathrm{global}}^{t,c}
= \frac{1}{N_{t,c}}
\sum_{i \in \mathcal{V}_{t,c}} q_i.
\label{eq:global_query}
\end{equation}
For GQA models, query heads are first merged according to their KV-head
groups before this averaging step. The following normalization is evaluated
independently for each KV head within the corresponding view-frame token
group:
\begin{equation}
a_i =
\frac{
\exp\!\left(\left(q_{\mathrm{global}}^{t,c}\right)^\top k_i\right)
}{
\sum_{j \in \mathcal{V}_{t,c}}
\exp\!\left(\left(q_{\mathrm{global}}^{t,c}\right)^\top k_j\right)
}.
\label{eq:view_frame_attn}
\end{equation}
Thus, $a_i$ represents the head-wise attention probabilities of token $i$.
We average them over KV heads and weight the result by the token hidden-state
norm:
\begin{equation}
s_i^{\mathrm{imp}} =
\mathrm{MeanHead}(a_i)\cdot \left\|v_i^K\right\|_2 .
\label{eq:importance}
\end{equation}
To improve robustness, we further compute a view-wise event-relevance term.
This term estimates the dominant scene content within each camera view and
measures whether a token is semantically aligned with the scene described by
its own view. Let $c(i)$ denote the camera view containing token $i$:
\begin{equation}
s_i^{\mathrm{event}}
= v_i^K \cdot \bar{v}_{c(i)}, \quad
\bar{v}_c
= \frac{1}{\left|\mathcal{V}_c\right|}
\sum_{j \in \mathcal{V}_c} v_j^K.
\label{eq:event}
\end{equation}
Here, $\bar{v}_c$ serves as the view-level scene prototype of the $c$-th
camera.
The final attention score is
\begin{equation}
I_i =
\left[s_i^{\mathrm{imp}}\right]_+
\cdot
\left[s_i^{\mathrm{event}}\right]_+.
\label{eq:adts_score_sink}
\end{equation}
Here, $[x]_+=\max(x,0)$ denotes the positive part of $x$. The
multiplicative form suppresses tokens that receive high attention scores
but deviate from the dominant semantics of their own camera view.

\subsection{Attention-Sink Visual Compensation}
The first component determines where complementary visual information should be preserved before token compression. In MLLMs, the BOS token often behaves as an attention sink, attracting substantial attention mass across layers (approximately 20--40\% in our observations, as illustrated in Figure~\ref{fig:teaser} (b)). However, its value representation does not explicitly encode visual semantics. Motivated by this attention pattern, DriveSink uses the BOS token as a stable carrier of visual context. At the compression layer, we define the low-score complement of the top-ranked visual tokens as the background token set, where background denotes tokens assigned relatively low utility by the shared attention score rather than necessarily belonging to the physical scene background. DriveSink aggregates this token set into a compact summary and injects it into the BOS representation.

Given the attention score in Eq.~\ref{eq:adts_score_sink} and a retention
ratio $r$, the Attention-Sink branch independently defines the background
tokens as the low-score complement of the top-ranked tokens:
\begin{equation}
\mathcal{V}_{\mathrm{high}} =
\mathrm{TopK}\left(\mathcal{V}^K, I, \lceil Nr \rceil\right), \quad
\mathcal{V}_{\mathrm{bg}} =
\mathcal{V}^K \setminus \mathcal{V}_{\mathrm{high}}.
\label{eq:keep_bg}
\end{equation}
Here, $\mathcal{V}_{\mathrm{high}}$ is only used to define the low-score background
set for sink compensation; it is not the final retained set produced by
the compression branch. Therefore, $\mathcal{V}_{\mathrm{bg}}$ should not be
interpreted as the exact set of visual tokens excluded by compression.

The sink summary is computed only from $\mathcal{V}_{\mathrm{bg}}$ rather than
from the full visual sequence. This avoids redundantly summarizing tokens
with high attention scores, and makes the BOS sink focus on complementary
background information. For background-token pooling,
we normalize the attention scores within the background set and apply
temperature-controlled softmax weighting. Let
$I_{\mathrm{bg}}=\{I_j\mid v_j^K\in\mathcal{V}_{\mathrm{bg}}\}$ denote the
scores associated with the background tokens. Then
\begin{equation}
\hat{s}_i =
\frac{I_i - \mu(I_{\mathrm{bg}})}
{\sigma(I_{\mathrm{bg}})}.
\label{eq:bg_score_norm}
\end{equation}
The normalized scores are converted into pooling weights by
\begin{equation}
w_i =
\frac{\exp(\hat{s}_i/\tau)}
{\sum_{j:\,v_j^K\in\mathcal{V}_{\mathrm{bg}}}
\exp(\hat{s}_j/\tau)}.
\label{eq:bg_weight}
\end{equation}

\begin{equation}
z_{\mathrm{drive}} =
\sum_{i:\,v_i^K\in\mathcal{V}_{\mathrm{bg}}}
w_i v_i^K.
\label{eq:drive_pool}
\end{equation}
The temperature $\tau$ controls the sharpness of this pooling operation:
smaller values make the most informative background tokens dominate the
summary, while larger values approach uniform mean pooling.

For multi-view driving inputs, the background-token pool contains tokens
from all camera views. DriveSink applies the same background-token pooling over
this low-score set, allowing the sink vector to summarize
background information across views without introducing an additional
view-level aggregation module.

\begin{table*}[t]
    \centering
    {
    \footnotesize 
    \setlength{\tabcolsep}{0.55mm}
    \renewcommand{\arraystretch}{1.0}

    \begin{tabular}{l c|| c c c c c c c c c c c c c}
            \toprule
            \multirow{2}{*}{\textbf{Method}} &
            \multirow{2}{*}{\textbf{Source}} &
            \multicolumn{6}{c}{\textbf{DriveLMM-o1}} &
            \textbf{LingoQA} &
            \multicolumn{5}{c}{\textbf{NuInstruct}} &
            \textbf{STSBench} \\
            \cmidrule(lr){3-8} \cmidrule(lr){9-9} \cmidrule(lr){10-14} \cmidrule(l){15-15}
            & &
            Risk$^\uparrow$ &
            Traffic$^\uparrow$ &
            Scene$^\uparrow$ &
            Relevance$^\uparrow$ &
            Missing$^\uparrow$ &
            Overall$^\uparrow$ &
            LingoJudge$^\uparrow$ &
            MAE$^\downarrow$ &
            Acc$^\uparrow$ &
            mAP$^\uparrow$ &
            BLEU$^\uparrow$ &
            Avg$^\uparrow$ &
            Avg$^\uparrow$ \\
            \midrule
            Vanilla & ICCV'25 & 33.38 & 48.67 & 30.82 & 37.34 & 26.73 & 38.63 & 70.6 & 6.47 & 58.43 & 48.22 & 23.21 & 30.85 & 42.53 \\
            \midrule
            \multicolumn{15}{c}{\textit{Remaining 25\% Tokens}} \\
            VisPruner & ICCV'25 & 33.19 & 49.79 & 29.49 & 41.22 & 24.26 & 38.45 & 67.0 & 7.91 & 57.61 & 39.07 & 24.49 & 28.31 & 42.53 \\
            DivPrune & CVPR'25 & 32.13 & 48.81 & 29.84 & 34.55 & 26.10 & 37.40 & 66.8 & 6.79 & 55.39 & 39.46 & 26.35 & 28.60 & 40.58 \\
            PACT & CVPR'25 & 30.99 & 48.65 & 27.80 & 36.08 & 23.55 & 36.12 & 67.2 & 6.64 & 55.70 & \textbf{42.52} & 24.39 & 28.99 & 41.09 \\
            OTPrune & CVPR'26 & 32.97 & 48.50 & 30.55 & 35.80 & \textbf{27.01} & 38.15 & 66.6 & 6.76 & \textbf{56.28} & 40.36 & 25.12 & 28.75 & 42.33 \\
            \rowcolor{blue!5}
            \textbf{DriveSink} & \textbf{Ours} & \textbf{37.56} & \textbf{55.87} & \textbf{32.04} & \textbf{49.48} & 25.71 & \textbf{42.15} & \textbf{68.8} & \textbf{6.64} & 55.81 & 41.02 & \textbf{26.49} & \textbf{29.17} & \textbf{42.74} \\
            \midrule
            \multicolumn{15}{c}{\textit{Remaining 20\% Tokens}} \\
            VisPruner & ICCV'25 & 37.08 & 55.41 & 31.46 & 48.78 & 24.38 & 41.38 & 65.4 & 7.55 & 56.79 & 37.62 & 24.39 & 27.81 & 42.33 \\
            DivPrune & CVPR'25 & 32.13 & 48.43 & 29.84 & 34.66 & 26.06 & 37.40 & 66.6 & 6.82 & 55.20 & 39.05 & \textbf{26.89} & 28.58 & 41.09 \\
            PACT & CVPR'25 & 28.80 & 45.56 & 26.50 & 31.41 & 22.93 & 34.26 & 65.4 & 6.83 & 53.92 & \textbf{43.84} & 23.60 & 28.63 & 40.68 \\
            OTPrune & CVPR'26 & 32.99 & 49.33 & 30.63 & 36.17 & \textbf{26.84} & 38.22 & 66.8 & 6.68 & 55.68 & 39.56 & 25.78 & 28.59 & 42.02 \\
            \rowcolor{blue!5}
            \textbf{DriveSink} & \textbf{Ours} & \textbf{37.43} & \textbf{56.01} & \textbf{31.98} & \textbf{49.81} & 25.69 & \textbf{42.12} & \textbf{67.8} & \textbf{6.65} & \textbf{55.75} & 39.97 & 26.59 & \textbf{28.92} & \textbf{43.25} \\
            \midrule
            \multicolumn{15}{c}{\textit{Remaining 15\% Tokens}} \\
            VisPruner & ICCV'25 & 32.02 & 48.10 & 29.03 & 37.86 & 24.28 & 37.30 & 66.0 & 7.75 & 55.01 & 37.33 & 24.73 & 27.33 & 41.09 \\
            DivPrune & CVPR'25 & 31.93 & 48.84 & 29.41 & 34.51 & 25.74 & 37.17 & 65.0 & 6.96 & 54.89 & 38.44 & \textbf{26.91} & 28.32 & 40.99 \\
            PACT & CVPR'25 & 28.51 & 45.63 & 26.30 & 31.17 & 22.80 & 34.17 & 65.0 & 6.92 & 53.26 & \textbf{42.52} & 25.38 & 28.56 & 39.72 \\
            OTPrune & CVPR'26 & 32.12 & 48.41 & 29.58 & 34.67 & \textbf{26.06} & 37.31 & 66.4 & 6.78 & 54.96 & 39.60 & 26.40 & \textbf{28.55} & 42.33 \\
            \rowcolor{blue!5}
            \textbf{DriveSink} & \textbf{Ours} & \textbf{36.88} & \textbf{54.81} & \textbf{31.36} & \textbf{48.85} & 25.63 & \textbf{41.61} & \textbf{68.0} & \textbf{6.66} & \textbf{55.42} & 38.93 & 26.46 & 28.54 & \textbf{42.74} \\
            \midrule
            \multicolumn{15}{c}{\textit{Remaining 10\% Tokens}} \\
            VisPruner & ICCV'25 & 29.70 & 44.54 & 27.69 & 32.09 & 24.10 & 35.25 & 63.6 & 7.93 & 52.74 & 37.70 & 24.84 & 26.84 & 41.19 \\
            DivPrune & CVPR'25 & 31.89 & 48.40 & 29.56 & 34.73 & 25.56 & 37.32 & 62.8 & 6.94 & 54.78 & 37.54 & 26.90 & 28.07 & 38.93 \\
            PACT & CVPR'25 & 28.08 & 45.19 & 26.00 & 30.35 & 22.51 & 33.71 & 63.8 & 6.97 & 51.03 & \textbf{41.23} & 24.63 & 27.48 & 39.75 \\
            OTPrune & CVPR'26 & 32.10 & 48.91 & 29.63 & 34.56 & \textbf{26.04} & 37.50 & 64.0 & 6.97 & 53.70 & 37.75 & \textbf{27.30} & 27.95 & 40.89 \\
            \rowcolor{blue!5}
            \textbf{DriveSink} & \textbf{Ours} & \textbf{36.82} & \textbf{55.65} & \textbf{31.12} & \textbf{48.72} & 25.14 & \textbf{41.40} & \textbf{66.4} & \textbf{6.70} & \textbf{55.34} & 37.88 & 26.29 & \textbf{28.20} & \textbf{42.43} \\
            \bottomrule
    \end{tabular}
    }
    \caption{Performance comparison under different token retention rates across four benchmarks. For the NuInstruct benchmark, Avg.\ is computed as $(\mathrm{Accuracy} + \mathrm{mAP} + \mathrm{BLEU} - \mathrm{MAE})/4$.}
    \label{tab:results}
\end{table*}

Finally, the visual summary is written into the BOS state through a
norm-scaled residual update:
\begin{equation}
\hat{z} =
\frac{z_{\mathrm{drive}}}{\left\|z_{\mathrm{drive}}\right\|_2}, \quad
\widetilde{h}_{\mathrm{BOS}}^K =
h_{\mathrm{BOS}}^K +
\lambda \left\|h_{\mathrm{BOS}}^K\right\|_2 \hat{z}.
\label{eq:bos_injection}
\end{equation}
Scaling by the original BOS norm keeps the injected residual consistent
with the hidden-state magnitude already used by the LLM. In effect, this
update redirects information from background visual tokens into the BOS
position that the model already attends to.

\subsection{Spatiotemporal Saliency Token Compression}
The compression branch operates independently of the Attention-Sink branch and is solely responsible for selecting the visual tokens retained in subsequent decoder layers. It directly reuses the attention score defined in Eq.~\ref{eq:adts_score_sink} as the token utility estimate, without relying on the background-token set used for sink compensation or introducing an additional scoring model. Retained tokens are selected under diversity constraints to preserve high-value visual evidence while reducing redundancy across views and regions.

Given the retention budget $k=\lceil Nr\rceil$, DriveSink constructs the
retained set by combining the attention score with token dissimilarity.
For a candidate token $j$, its score-calibrated distance from token $i$ is
defined as

\begin{equation}
d(i,j) = (1-\mathrm{cos}(v_i,v_j)) \times I_j .
\label{eq:ic_fps_distance}
\end{equation}
Here, $1-\mathrm{cos}(v_i,v_j)$ measures the visual-feature difference,
while $I_j$ weights candidate $j$ by its attention score. The retained set
is initialized as
\begin{equation}
\mathcal{V}_{\mathrm{keep}}^{(1)}
=
\left\{
v_{i^*} \;\middle|\;
i^*=\arg\max_i\ \min_{j:\,j\ne i} d(j,i)
\right\},
\label{eq:ic_fps_seed}
\end{equation}
and then expanded recursively:
\begin{equation}
i_t^*
 =
\arg\max_{i:\,v_i\notin\mathcal{V}_{\mathrm{keep}}^{(t-1)}}
\ \min_{j:\,v_j\in\mathcal{V}_{\mathrm{keep}}^{(t-1)}} d(j,i).
\label{eq:ic_fps_next}
\end{equation}
The selected token is then added to the retained set:
\begin{equation}
\mathcal{V}_{\mathrm{keep}}^{(t)}
=\mathcal{V}_{\mathrm{keep}}^{(t-1)}\cup\{v_{i_t^*}\}.
\label{eq:ic_fps_update}
\end{equation}
The constraint $j\ne i$ removes the self-distance. Tokens are iteratively
added until $\mathcal{V}_{\mathrm{keep}}=\mathcal{V}_{\mathrm{keep}}^{(k)}$,
balancing attention score and feature diversity. Selection is performed
independently within each camera view, retaining $\lceil |V_c|r\rceil$
tokens per view to maintain view balance.

The retained visual tokens are passed to the remaining decoder layers, while the final unretained visual tokens are excluded from subsequent decoding. The low-score background subset has already been summarized into the BOS state by the independent Attention-Sink branch:
\begin{equation}
H^L =
D_{K+1:L}
\left(
\left[
\widetilde{h}_{\mathrm{BOS}}^K,
S,
\mathcal{V}_{\mathrm{keep}},
I_{\mathrm{text}}
\right]
\right).
\label{eq:compressed_forward}
\end{equation}
Here $S$ denotes non-visual special tokens and $I_{\mathrm{text}}$ denotes instruction tokens. Thus, the sink branch summarizes low-score background evidence, while the compressor reduces attention, FFN, KV-cache, and latency costs in later layers.

\section{Experiments}

\begin{table}[t]
  \centering
  \footnotesize
  \setlength{\tabcolsep}{0.5mm}
  \renewcommand{\arraystretch}{1.1}
  \resizebox{\columnwidth}{!}{
    \begin{tabular}{@{}llccccccc@{}}
      \toprule
      \multirow{2}{*}{\textbf{Ret.}} &
      \multirow{2}{*}{\textbf{Method}} &
      \multicolumn{6}{c}{\textbf{DriveLMM-o1}} &
      \textbf{STSBench} \\
      \cmidrule(lr){3-8} \cmidrule(l){9-9}
      & & Risk$^\uparrow$ & Traffic$^\uparrow$ & Scene$^\uparrow$ & Relevance$^\uparrow$ & Missing$^\uparrow$ & Overall$^\uparrow$ & Avg.$^\uparrow$ \\
      \midrule
      100\% & Vanilla & 33.38 & 48.67 & 30.82 & 37.34 & 26.73 & 38.63 & 42.53 \\
      \midrule
      \multirow{3}{*}{25\%}
      & Prune2Drive & 33.18 & 51.93 & 30.38 & 44.79 & 27.99 & 40.06 & 41.30 \\
      & MVPruner & 34.66 & 52.52 & 30.56 & 44.46 & \textbf{28.92} & 41.11 & 42.12 \\
      & DriveSink & \textbf{37.56} & \textbf{55.87} & \textbf{32.04} & \textbf{49.48} & 25.71 & \textbf{42.15} & \textbf{42.74} \\
      \midrule
      \multirow{3}{*}{10\%}
      & Prune2Drive & 30.07 & 47.20 & 30.29 & 32.93 & 26.00 & 38.46 & 40.68 \\
      & MVPruner & 31.84 & 48.75 & \textbf{31.53} & 34.94 & \textbf{27.13} & 39.19 & 41.30 \\
      & DriveSink & \textbf{36.82} & \textbf{55.65} & 31.12 & \textbf{48.72} & 25.14 & \textbf{41.40} & \textbf{42.43} \\
      \bottomrule
    \end{tabular}
  }
  \caption{Comparison with driving-specific compression methods on DriveLMM-o1 and STSBench using DriveMM as the common backbone. Bold values indicate the best compressed result at each retention ratio.}
  \label{tab:supp_driving_baselines}
\end{table}

\begin{figure*}[t]
  \centering
  \includegraphics[width=\textwidth]{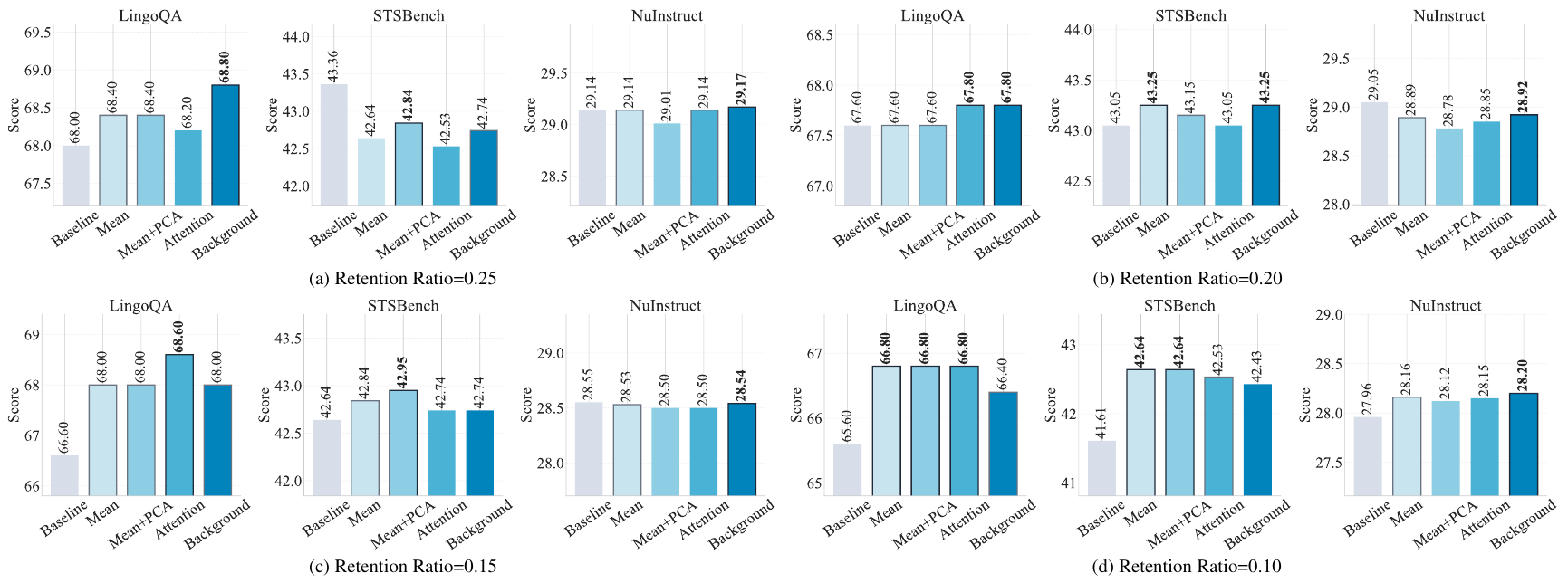}
  \caption{Ablation of attention sink construction strategies on LingoQA,
  STSBench, and NuInstruct under 25\%, 20\%, 15\%, and 10\% token
  retention rates.}
  \label{fig:ablation_module}
\end{figure*}

\begin{figure}[t]
  \centering
  \includegraphics[width=\columnwidth]{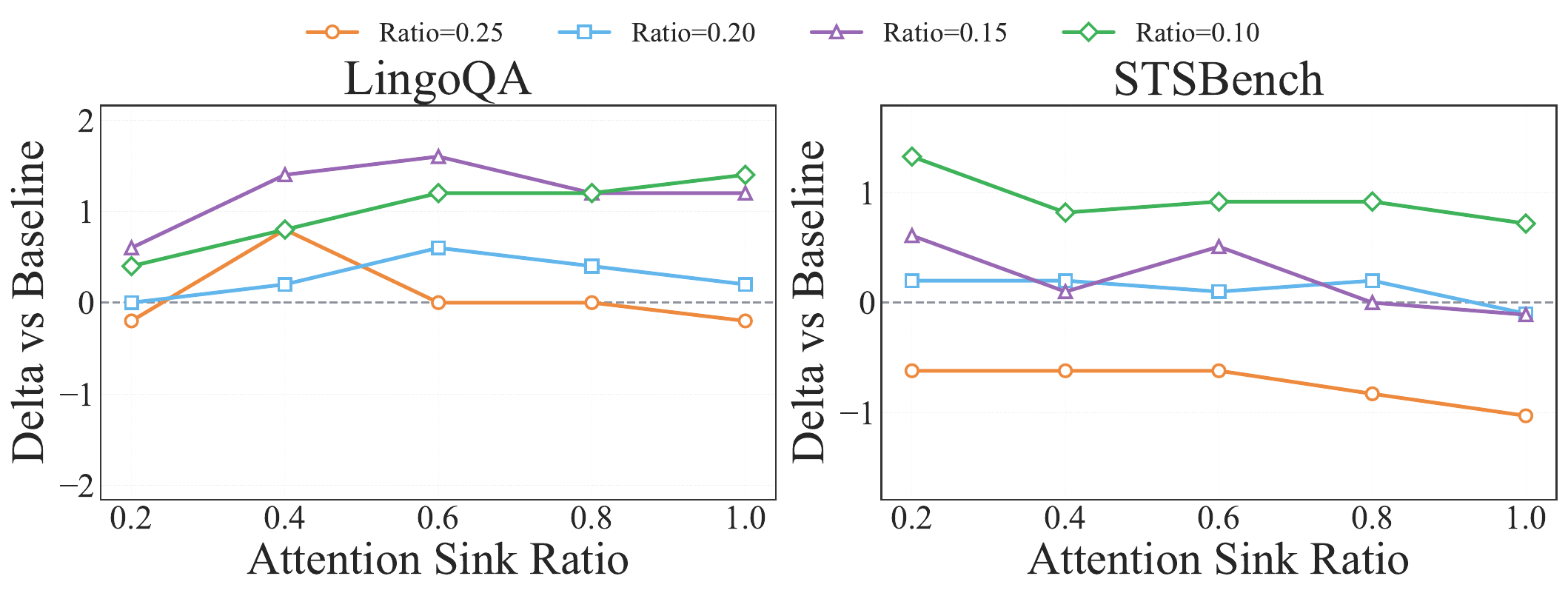}
  \caption{Ablation of the fusion ratio between the attention sink vector
  and the BOS token on LingoQA and STSBench.}
  \label{fig:ablation_sink}
\end{figure}


\subsection{Implementation Details}

All experiments are conducted on four NVIDIA H20 GPUs. Unless otherwise specified, results are averaged over multiple runs. For DriveLMM-o1, we use GPT-5.4 mini as the evaluator. For NuInstruct, the average score is computed as $(\mathrm{Accuracy}+\mathrm{mAP}+\mathrm{BLEU}-\mathrm{MAE})/4$. DriveSink applies pruning and Sink compensation at the fourth decoder layer, while all comparison methods follow their respective official pruning configurations.
We adopt DriveMM \cite{huang2025robotron} as the backbone for evaluating DriveSink. DriveMM follows a general-purpose multimodal architecture composed of a SigLIP~\cite{zhai2023sigmoid} vision encoder and a Llama-3.1-8B~\cite{grattafiori2024llama} language-model backbone. This backbone offers a unified multimodal framework for evaluating the performance and efficiency of DriveSink.

\subsection{Benchmark Details}
To evaluate multimodal understanding and reasoning in autonomous driving, we use four benchmarks: DriveLMM-o1 \cite{ishaq2025drivelmm}, LingoQA \cite{marcu2024lingoqa}, NuInstruct \cite{ding2024holistic}, and STSBench \cite{fruhwirth2026stsbench}. They respectively assess step-by-step driving reasoning, real-world video question answering and behavior understanding, multi-view and multi-frame comprehension, and spatio-temporal reasoning. Together, they cover scene perception, temporal modeling, behavior understanding, and driving decision-making, providing a comprehensive evaluation of effectiveness and generalization.

\subsection{Main Results}
Table~\ref{tab:results} presents the main results. DriveSink achieves the highest DriveLMM-o1 Overall score across all retention ratios, with strong performance on Risk, Traffic, Scene, and Relevance, demonstrating effective preservation of task-relevant visual information.
At 10\% retention, DriveSink preserves 94.1\% and 99.8\% of Vanilla performance on LingoQA and STSBench, respectively. On NuInstruct, it achieves the best average score at 25\%, 20\%, and 10\% retention, demonstrating robust performance across diverse driving tasks.

Table~\ref{tab:supp_driving_baselines} further compares DriveSink with Prune2Drive~\cite{xiong2026prune2drive} and MVPruner~\cite{yang2026mvpruner} using DriveMM as the common backbone. DriveSink outperforms both methods on DriveLMM-o1 Overall and STSBench at both retention ratios, with larger gains under aggressive compression. At 10\% retention, it surpasses the strongest compressed baseline by 2.21 on DriveLMM-o1 Overall and 1.13 on STSBench. These results support the effectiveness of combining diversity-aware token selection with independent attention-sink compensation.

\subsection{Efficiency Analysis}
Table~\ref{tab:efficiency} reports the inference efficiency of DriveSink on NuInstruct and STSBench at a 10\% token retention ratio. PACT achieves the highest prefill speedup, whereas DriveSink provides lower prefill acceleration but retains higher task scores on both benchmarks. DriveSink nevertheless improves prefill and decode throughput over the uncompressed baseline while reducing computational overhead, demonstrating favorable inference efficiency under aggressive token compression.

Compared with the variant without the sink branch, adding the sink branch introduces very little extra cost, while the overall throughput and FLOPs remain almost unchanged. At the same time, the sink branch further improves performance on both benchmarks. These results show that the proposed design can effectively capture low-score background visual information that complements the tokens retained by the independent compression branch, with only a small loss in efficiency. Overall, the design provides a good balance between task performance and computational efficiency.

\subsection{Ablation Study}

\subsubsection{Sink Module Ablation.}
Table~\ref{tab:ablation} evaluates the contribution of the Attention Sink across retention ratios. Adding the sink consistently improves LingoQA, from 66.6 to 68.0 at 15\% retention and from 65.6 to 66.4 at 10\%. Its benefits on STSBench and NuInstruct are generally positive but task-dependent, with occasional degradation potentially arising from information overlap between the two branches. Further ablations examine sink construction and fusion strength, while empirical quantification of this overlap remains open.

\begin{table}[t]
    \centering
    {
    \scriptsize
    \setlength{\tabcolsep}{0.20mm}
    \renewcommand{\arraystretch}{0.9}

    \begin{tabular}{l l c c c c}
            \toprule
            \multirow{2}{*}{\textbf{Dataset}} & \multirow{2}{*}{\textbf{Method}}
            & \multicolumn{2}{c}{\textbf{Throughput Speedup}}
            & \multirow{2}{*}{\makecell{\textbf{Avg. Score}\\(Retention)}}
           & \multirow{2}{*}{\makecell[c]{\textbf{Flops}\\\textbf{Speedup} $\uparrow$}} \\
            \cmidrule(lr){3-4}
            & & Prefill$^\uparrow$ & Decode$^\uparrow$ & & \\
            \midrule
            \multirow{7}{*}{NuInstruct}
              & Vanilla      & 1.00$\times$ & 1.00$\times$ & 30.85 (100.0\%) & 1.0$\times$  \\
              & + VisPruner  & 2.15$\times$ & 1.68$\times$ & 26.84 (87.0\%)  & 2.85$\times$ \\
              & + DivPrune   & 3.79$\times$ & 1.49$\times$ & 28.07 (91.0\%)  & \textbf{8.98}$\times$ \\
              & + PACT       & \textbf{5.92}$\times$ & 1.78$\times$ & 27.48 (89.1\%)  & 6.05$\times$
 \\
              & + OTPrune    & 1.78$\times$ & 1.74$\times$ & 27.95 (90.6\%)  & \textbf{8.98}$\times$ \\
              & + DriveSink(No Sink) & 3.20$\times$ & 1.47$\times$ & 27.96 (90.6\%) & 4.51$\times$  \\
              & + DriveSink & 3.19$\times$ & 1.42$\times$ & \textbf{28.20 (91.4\%)} & 4.51$\times$ \\
            \midrule
            \multirow{7}{*}{STSBench}
              & Vanilla      & 1.00$\times$ & 1.00$\times$ & 42.53 (100.0\%) & 1.0$\times$   \\
              & + VisPruner  & 1.47$\times$ & 1.08$\times$ & 41.19 (96.8\%)  & 2.79$\times$   \\
              & + DivPrune   & 4.08$\times$ & 0.76$\times$ & 38.93 (91.5\%) & \textbf{7.75}$\times$   \\
              & + PACT       & \textbf{5.88}$\times$ & 1.24$\times$ & 39.75 (93.5\%)  & 5.50$\times$    \\
              & + OTPrune    & 1.97$\times$ & 0.92$\times$ & 40.89 (96.1\%) & \textbf{7.75}$\times$   \\
              & + DriveSink(No Sink) & 3.15$\times$ & 0.96$\times$ & 41.61 (97.8\%) & 4.20$\times$  \\
              & + DriveSink & 3.17$\times$ & 1.02$\times$ & \textbf{42.43 (99.8\%)} & 4.20$\times$  \\
            \bottomrule
    \end{tabular}
    }
    \caption{Efficiency comparison on NuInstruct and STSBench at a 10\% token retention ratio. Throughput and FLOP speedups ($\mathrm{FLOPs}_{\mathrm{Vanilla}} / \mathrm{FLOPs}_{\mathrm{method}}$, larger is better) are reported relative to the Vanilla DriveMM baseline, and score retention is shown in parentheses. ``No Sink'' denotes the compressor-only DriveSink variant.}
    \label{tab:efficiency}
\end{table}

\begin{table}[t]
    \centering
    \setlength{\tabcolsep}{0.5mm}
    \renewcommand{\arraystretch}{1.1}

    \begin{tabular}{l l c c c}
            \toprule
            \textbf{Ratio} & \textbf{Method} &
            \textbf{LingoQA} & \textbf{STSBench} & \textbf{NuInstruct} \\
            \midrule
            100\% & Baseline & 70.6 & 42.53 & 30.85 \\
            \midrule
            \multirow{2}{*}{25\%}
              & + Compression & 68.0 & \textbf{43.36} & 29.14 \\
              & + Attention Sink & \textbf{68.8} & 42.74 & \textbf{29.17} \\
            \midrule
            \multirow{2}{*}{20\%}
              & + Compression & 67.6 & 43.05 & \textbf{29.05} \\
              & + Attention Sink & \textbf{67.8} & \textbf{43.25} & 28.92 \\
            \midrule
            \multirow{2}{*}{15\%}
              & + Compression & 66.6 & 42.64 & \textbf{28.55} \\
              & + Attention Sink & \textbf{68.0} & \textbf{42.74} & 28.54 \\
            \midrule
            \multirow{2}{*}{10\%}
              & + Compression & 65.6 & 41.61 & 27.96 \\
              & + Attention Sink & \textbf{66.4} & \textbf{42.43} & \textbf{28.20} \\
            \bottomrule
    \end{tabular}
    \caption{Ablation of the Attention-Sink branch at different token retention ratios using DriveMM as the backbone. ``+ Compression'' denotes the compressor-only variant, while ``+ Attention Sink'' adds sink compensation to the same compressor. Bold values indicate the better result within each retention ratio and benchmark.}
    \label{tab:ablation}
\end{table}

\begin{table}[t]
  \centering
  \footnotesize
  \setlength{\tabcolsep}{0.7mm}
  \renewcommand{\arraystretch}{1.1}
  \begin{tabular*}{\columnwidth}{@{}c@{\extracolsep{\fill}}lrr@{}}
    \toprule
    \textbf{Norm} & \textbf{Sim.} & \textbf{Accuracy} & $\Delta$ \\
    \midrule
    \cmark & Dot product & \textbf{42.74} & -- \\
    \xmark  & Dot product & 41.71 & $-1.03$ \\
    \cmark & Cosine      & 42.22 & $-0.52$ \\
    \xmark  & Cosine      & 41.40 & $-1.34$ \\
    \bottomrule
  \end{tabular*}
  \caption{Ablation of norm weighting (Eq.~\ref{eq:importance}) and event-relevance similarity (Eq.~\ref{eq:event}) in Attention Score Estimation on STSBench at 25\% token retention.}
  \label{tab:norm_ablation}
\end{table}

\subsubsection{Sink Construction Strategy Ablation.}
Figure~\ref{fig:ablation_module} further investigates how the visual summary injected into the Attention Sink should be constructed. We compare four sink construction strategies. \emph{Mean} uniformly averages all visual tokens, while \emph{Mean+PCA} performs view-wise averaging followed by principal-component-based multi-view aggregation with a coherence gate. \emph{Attention} applies temperature-controlled softmax weighting using token feature norms, and \emph{Background} aggregates low-score visual tokens identified by the shared attention score. Although \emph{Attention} and \emph{Mean+PCA} perform well in some settings, their broader aggregation may introduce information redundant with the retained token sequence. In contrast, \emph{Background} provides more stable performance by preserving complementary low-score visual evidence. We therefore adopt it as the default strategy, highlighting that sink effectiveness depends not only on whether a sink is used, but also on the complementarity of the information summarized within it.

\subsubsection{Sink--BOS Fusion Ratio Ablation.}
Figure~\ref{fig:ablation_sink} examines the effect of the Sink--BOS fusion ratio on LingoQA and STSBench. A ratio of 0 leaves BOS unchanged, while larger ratios inject more visual context. Stronger fusion generally benefits LingoQA under aggressive compression but may degrade STSBench. We therefore adopt 0.4 as a balanced choice. These results suggest that effective sink compensation requires balancing visual information injection with preservation of the original BOS representation, while minimizing redundancy with retained tokens.

\subsubsection{Attention Score Estimation Ablation.}
We investigate the contribution of norm weighting in Eq.~\ref{eq:importance} and view-level relevance in Eq.~\ref{eq:event} within the Attention Score Estimation module through a $2\times2$ ablation on STSBench at 25\% token retention. As shown in Table~\ref{tab:norm_ablation}, removing norm weighting, replacing the dot product with cosine similarity, and applying both modifications reduce accuracy from 42.74 to 41.71, 42.22, and 41.40, respectively. These results support the effectiveness of magnitude-aware scoring, while the potential influence of feature-norm bias warrants further investigation.

\section{Conclusion}
We presented DriveSink, a training-free visual token compression framework for autonomous-driving MLLMs that decouples attention-sink compensation from diversity-aware token selection, preserving complementary visual context through BOS injection. Experiments across four driving benchmarks demonstrate a favorable accuracy--efficiency trade-off. At 10\% retention, DriveSink achieves the best DriveLMM-o1 Overall among compressed methods, retains 99.8\% of Vanilla STSBench performance, and delivers up to a 3.19$\times$ prefill speedup. Ablations show that sink compensation often improves performance with negligible overhead, while occasional degradation motivates adaptive sink construction and task-aware fusion.

\bibliography{reference}

\clearpage
\appendix

\section*{Supplementary Material}
\subsection{Additional Benchmark Details}
We evaluate DriveSink on four autonomous-driving benchmarks covering step-wise reasoning, video question answering, holistic multi-view understanding, and scenario-level spatiotemporal reasoning. Table~\ref{tab:benchmark_details} summarizes their input modalities, task characteristics, and reported metrics.

\begin{table*}[!t]
  \centering
  \footnotesize
  \setlength{\tabcolsep}{1.0mm}
  \renewcommand{\arraystretch}{1.2}
  \begin{tabularx}{\textwidth}{@{}l p{34mm} X p{32mm}@{}}
    \toprule
    \textbf{Benchmark} & \textbf{Input Modality} & \textbf{Task Characteristics} & \textbf{Metrics Reported Here} \\
    \midrule
    \multicolumn{4}{@{}l}{\textit{Autonomous-Driving Benchmarks}} \\
    \addlinespace[1pt]
    DriveLMM-o1 & Six-view driving keyframes & Step-wise VQA covering perception, prediction, and planning. & Risk, Traffic, Scene, Relevance, Missing, Overall \\
    LingoQA & Short driving videos & Driving VQA evaluated with the automatic Lingo-Judge truthfulness evaluator. & LingoJudge \\
    NuInstruct & Multi-view driving videos & Instruction-following QA across four tasks and 17 driving subtasks. & MAE, Accuracy, mAP, BLEU, Avg. \\
    STSBench & Multi-view driving scenarios & Human-verified multiple-choice questions for spatiotemporal scenario understanding. & Avg. \\
    \midrule
    \bottomrule
  \end{tabularx}
  \caption{Benchmark details. Inputs and task characteristics follow the respective source papers; the last column lists the metrics reported here.}
  \label{tab:benchmark_details}
\end{table*}

\subsubsection{Autonomous-Driving Benchmarks}

\textbf{DriveLMM-o1} is a step-by-step driving-reasoning benchmark with six-view keyframe images, more than 18K training VQA samples and more than 4K test samples. Its questions cover perception, prediction, and planning, and each sample is paired with a step-wise reasoning trace. Because the final response depends on multiple intermediate reasoning steps, evidence removed during compression can affect not only object recognition but also subsequent prediction and planning decisions. We report the Risk, Traffic, Scene, Relevance, Missing, and Overall fields used by the benchmark evaluation. These fields provide a more detailed view of where compression changes the model's reasoning behavior than a single aggregate score alone.

\textbf{LingoQA} is a driving-video VQA benchmark containing 28K unique short video scenarios and 419K annotations. It evaluates whether a model can connect temporally evolving road evidence with natural-language questions and responses. This setting is useful for token compression because brief actions or scene changes may be represented by only a small subset of the visual sequence. Its Lingo-Judge evaluator measures the truthfulness of generated responses and was introduced as an automatic alternative to direct human assessment. We report the LingoJudge score in the main comparison.

\textbf{NuInstruct} provides 91K multi-view video--QA pairs across four tasks and 17 subtasks. Its instructions require holistic spatial, temporal, and multi-view understanding, so relevant evidence may be distributed across different cameras and frames rather than concentrated in a single image. This property makes NuInstruct particularly useful for evaluating whether compression preserves complementary information from multiple views. We report MAE, Accuracy, mAP, and BLEU, which jointly reflect performance across its heterogeneous task types, and follow the aggregate score used in the main paper,
\begin{equation}
\mathrm{Avg.}=
\frac{\mathrm{Accuracy}+\mathrm{mAP}+\mathrm{BLEU}-\mathrm{MAE}}{4}.
\end{equation}
Higher Accuracy, mAP, and BLEU values improve the aggregate, whereas lower MAE is preferred. The combination of multiple task-specific metrics exposes whether a compression method benefits one capability while degrading another.

\textbf{STSBench} is a scenario-based benchmark built on nuScenes. It contains 43 predefined traffic scenarios and 971 human-verified multiple-choice questions that assess ego actions and interactions among traffic participants. Answering these questions requires reasoning over spatial relations between road agents and their evolution across frames. Its multi-view, multi-frame evidence therefore directly tests whether compressed representations preserve cross-view spatial structure and temporal interactions. The multiple-choice format also complements the open-ended generation setting of DriveLMM-o1 and LingoQA by reducing the influence of response wording. We report the average score used by its official evaluation setting.

\subsubsection{Evaluation Protocol}
For every benchmark, all methods use the same backbone, visual input configuration, prompt format, and official evaluation protocol. The token retention ratio applies only to visual tokens; text tokens and the LLM backbone remain unchanged. We evaluate each compression method under the same retention ratios and report the benchmark-specific metrics listed in Table~\ref{tab:benchmark_details}.

\subsection{Additional Implementation Details}

Table~\ref{tab:implementation_details} summarizes the implementation settings used in the main experiments. We use DriveMM as the backbone, with SigLIP as the vision encoder and Llama-3.1-8B as the language model. All experiments are conducted on four NVIDIA H20 GPUs.

\begin{table}[!htbp]
  \centering
  \footnotesize
  \setlength{\tabcolsep}{0.7mm}
  \renewcommand{\arraystretch}{1.1}
  \begin{tabularx}{\columnwidth}{@{}lX@{}}
    \toprule
    \textbf{Component} & \textbf{Setting} \\
    \midrule
    Backbone & DriveMM \\
    Vision encoder & SigLIP \\
    Language model & Llama-3.1-8B \\
    Hardware & Four NVIDIA H20 GPUs \\
    Token retention & 25\%, 20\%, 15\%, and 10\% \\
    DriveSink pruning/Sink layer & Layer 4 \\
    Baseline pruning layers & Respective official settings \\
    Sink fusion strength & $\lambda=0.4$ \\
    Attention grouping & View-frame token group \\
    Event relevance & Computed independently for each view \\
    Token selection & Performed independently within each view \\
    Sink construction & Attention-weighted token pooling \\
    \bottomrule
  \end{tabularx}
  \caption{Implementation settings used in the main experiments. DriveSink-specific settings do not impose a common pruning layer on the baselines.}
  \label{tab:implementation_details}
\end{table}

For a view-frame token group $V_{t,c}$, the attention probability is normalized over tokens from camera $c$ at time step $t$. Event relevance is computed view-wise to characterize the scene content of each camera without mixing statistics across views. The resulting attention score is shared by the Attention-Sink and compression operations. Both are applied at Layer 4 in the main experiments: the former summarizes low-score background visual evidence into the BOS state, whereas the latter independently selects the visual tokens retained by subsequent decoder layers. The retention ratio is applied only to visual tokens; text and special tokens are not pruned. The BOS representation is modified by the Attention-Sink branch.

\subsubsection{Pruning Configurations and Efficiency Metrics}
DriveSink performs visual-token pruning and sink compensation at Layer 4, while competing methods follow their respective official pruning-layer configurations. FLOP reductions therefore depend on both token retention ratios and pruning-layer placement.

The FLOP speedup in Table~\ref{tab:efficiency} of the main paper is defined as the ratio of Vanilla FLOPs to method FLOPs. Prefill and decode speedups are throughput ratios and should not be interpreted as end-to-end latency speedups. The pruning-layer difference is important when comparing these efficiency metrics, even under the same nominal visual-token retention ratio.

\subsubsection{Global and Per-View Token Budgets}
Let $N=\sum_{c=1}^{C}N_c$ be the number of original visual tokens, where $N_c=|V_c|$ is the number of tokens associated with camera view $c$ and $C$ is the number of nonempty views. Algorithm~1 defines the global budget $k=\lceil Nr\rceil$ for a target retention ratio $r$. The Sink branch uses this budget to construct the score-based high-utility set and its low-score complement. The per-view selection rule described in the main paper assigns
\begin{equation}
 k_c=\lceil N_c r\rceil,\qquad
 k_{\mathrm{view}}=\sum_{c=1}^{C} k_c.
 \label{eq:supp_view_budget}
\end{equation}
Independent rounding may yield a total slightly larger than the nominal global budget:
\begin{equation}
 k\leq k_{\mathrm{view}}\leq k+C-1.
 \label{eq:supp_rounding}
\end{equation}
Algorithm 1 describes token selection under the global budget k. With independent per-view rounding and no subsequent budget adjustment, the number of retained tokens becomes kview, yielding an actual retention ratio of $|V_{\mathrm{keep}}|/N$. 

\subsection{Additional Ablation Study}

\subsubsection{Effect of the Pruning Layer}
The pruning layer determines both the maturity of the visual representations used for token selection and the number of subsequent decoder layers that benefit from the shortened sequence. In each configuration, visual-token pruning and Attention-Sink compensation are performed at the same decoder layer $K$. The two operations remain independent, but use the hidden states and shared attention score computed at that layer. We vary $K$ from 2 to 10 while keeping all other settings unchanged. Table~\ref{tab:pruning_layer} reports the results at 20\% and 10\% token retention on STSBench and NuInstruct.

\begin{table}[!htbp]
  \centering
  \footnotesize
  \setlength{\tabcolsep}{0.4mm}
  \renewcommand{\arraystretch}{1.1}
  \begin{tabular*}{\columnwidth}{@{}l@{\extracolsep{\fill}}cccc@{}}
    \toprule
    \multirow{2}{*}{\textbf{Setting}} & \multicolumn{2}{c}{\textbf{STSBench}$^\uparrow$} & \multicolumn{2}{c}{\textbf{NuInstruct}$^\uparrow$} \\
    \cmidrule(lr){2-3}\cmidrule(lr){4-5}
    & \textbf{20\%} & \textbf{10\%} & \textbf{20\%} & \textbf{10\%} \\
    \midrule
    DriveMM (100\%) & \multicolumn{2}{c}{42.53} & \multicolumn{2}{c}{30.85} \\
    \midrule
    Layer 2  & 37.59 & 36.77 & 28.30 & 27.22 \\
    Layer 4  & \textbf{43.25} & 42.43 & 28.92 & 28.20 \\
    Layer 6  & 43.15 & \textbf{43.15} & 28.85 & 28.28 \\
    Layer 8  & 42.02 & 41.30 & 28.79 & 28.25 \\
    Layer 10 & 42.22 & 40.68 & \textbf{29.57} & \textbf{28.92} \\
    \bottomrule
  \end{tabular*}
  \caption{Effect of pruning-layer placement at 20\% and 10\% visual-token retention on STSBench and NuInstruct. The uncompressed DriveMM results are included for reference. Bold values indicate the best result among pruning layers within each retention ratio.}
  \label{tab:pruning_layer}
\end{table}

Pruning at Layer 2 leads to substantial degradation on both benchmarks, indicating that very early hidden states are not yet sufficiently informative for aggressive token selection. Moving pruning to the middle layers markedly improves performance. On STSBench, Layer 4 performs best at 20\% retention, while Layer 6 performs best at 10\% retention. NuInstruct exhibits a different preference: Layer 10 achieves the highest score at both retention ratios, suggesting that its heterogeneous instruction-following tasks benefit from more visual-language interaction before pruning. However, delaying pruning also reduces the number of decoder layers that operate on the compressed sequence. We therefore use Layer 4 in the main experiments as a balanced choice: it provides consistently strong performance across both benchmarks and retention ratios while preserving the computational advantage of pruning early in the decoder.

\subsubsection{Effect of the Sink Position}
We further examine whether the effectiveness of visual compensation depends on the token position that receives the pooled background summary. We compare the BOS token, the token immediately following BOS (denoted as \texttt{BOS+1}), the first visual token (\texttt{visual\_first}), and the last visual token (\texttt{visual\_last}). Only the injection position is changed; the attention score, pooled visual summary, and compression configuration remain unchanged. Table~\ref{tab:sink_position} reports the results at 20\% and 10\% token retention on STSBench and NuInstruct.

\begin{table}[!htbp]
  \centering
  \footnotesize
  \setlength{\tabcolsep}{1.0mm}
  \renewcommand{\arraystretch}{1.1}
  \begin{tabular*}{\columnwidth}{@{}l@{\extracolsep{\fill}}cccc@{}}
    \toprule
    \multirow{2}{*}{\textbf{Position}} & \multicolumn{2}{c}{\textbf{STSBench}$^\uparrow$} & \multicolumn{2}{c}{\textbf{NuInstruct}$^\uparrow$} \\
    \cmidrule(lr){2-3}\cmidrule(lr){4-5}
    & \textbf{20\%} & \textbf{10\%} & \textbf{20\%} & \textbf{10\%} \\
    \midrule
    DriveMM (100\%) & \multicolumn{2}{c}{42.53} & \multicolumn{2}{c}{30.85} \\
    \midrule
    No Sink & 43.05 & 41.61 & 29.05 & 27.96 \\
    BOS & 43.25 & 42.43 & 28.92 & 28.20 \\
    BOS+1 & 42.84 & 42.22 & 28.99 & 28.30 \\
    visual\_first & 43.05 & 41.61 & 29.03 & 27.96 \\
    visual\_last & 43.05 & 41.61 & 29.05 & 27.97 \\
    \bottomrule
  \end{tabular*}
  \caption{Effect of the visual-summary injection position at 20\% and 10\% visual-token retention on STSBench and NuInstruct. The uncompressed DriveMM results are included for reference, and ``No Sink'' denotes the compressor-only variant.}
  \label{tab:sink_position}
\end{table}

The effectiveness of sink compensation depends strongly on the injection position. Injecting the summary into \texttt{BOS+1} produces a measurable effect, but its behavior differs across benchmarks. On STSBench, it is weaker than BOS at both retention ratios (42.84 vs.\ 43.25 at 20\%, and 42.22 vs.\ 42.43 at 10\%). On NuInstruct, however, \texttt{BOS+1} consistently outperforms BOS, improving the score from 28.92 to 28.99 at 20\% retention and from 28.20 to 28.30 at 10\% retention. These results indicate that a token immediately adjacent to BOS can carry the injected summary, although its effectiveness remains task dependent.

In contrast, injecting the same summary into the first or last visual token produces almost no change from the No-Sink variant. The STSBench scores are identical to No Sink at both retention ratios, while the NuInstruct differences are at most 0.02 points. These results are consistent with the motivation for using an early, frequently attended position as the carrier. BOS is a useful default in this comparison, despite the task-specific advantage of \texttt{BOS+1} on NuInstruct.

\ifdefined\FloatBarrier\FloatBarrier\fi

\subsubsection{Sink Injection without Pruning}
To separate the benefit of visual-summary injection from the removal of visual tokens, we apply the Sink branch to the uncompressed DriveMM model. All original visual tokens are retained throughout the decoder, with the Top-K ratio for sink construction set to 25\%. The top-ranked tokens are excluded from the pooling set, while the remaining low-score tokens are aggregated and injected into BOS without altering the visual sequence length.

\begin{table}[!htbp]
  \centering
  \footnotesize
  \setlength{\tabcolsep}{0.7mm}
  \renewcommand{\arraystretch}{1.1}
  \begin{tabular*}{\columnwidth}{@{}l@{\extracolsep{\fill}}rrr@{}}
    \toprule
    \textbf{Benchmark} & \textbf{Vanilla} & \textbf{+ Sink} & $\Delta$ \\
    \midrule
    STSBench & 42.53 & \textbf{42.95} & $+0.42$ \\
    LingoQA & 70.60 & \textbf{71.80} & $+1.20$ \\
    \bottomrule
  \end{tabular*}
  \caption{Sink injection without pruning (100\% visual-token retention). The Sink Top-$K$ ratio is fixed at 25\%. $\Delta$ denotes the absolute score change relative to Vanilla DriveMM.}
  \label{tab:supp_full_token_sink}
\end{table}

As shown in Table~\ref{tab:supp_full_token_sink}, Sink injection improves STSBench from 42.53 to 42.95 and LingoQA from 70.60 to 71.80, even though no visual tokens are removed. These improvements demonstrate the potential benefit of visual-summary injection without token pruning, while the specific contribution of the BOS attention-sink property and the variability of the observed gains require further investigation.

These results also help interpret cases where compressed DriveSink outperforms Vanilla. One possible factor is the removal of redundant or distracting information in repetitive driving scenes; another is the additional visual context injected into BOS.

\ifdefined\FloatBarrier\FloatBarrier\fi

\subsection{Reproducibility Details}
All methods are evaluated with the same DriveMM backbone, visual input configuration, prompt format, and benchmark-specific evaluation protocol. Retention ratios are defined with respect to the original number of visual tokens. Text and special tokens are never included in the pruning budget. For multi-view videos, attention probabilities are normalized within each view-frame token group, event relevance is computed independently for each camera view, and retained-token selection is also performed view-wise.

In the main DriveSink configuration, visual-token pruning and Attention-Sink compensation are both applied at Layer 4. Baselines follow their respective official pruning-layer configurations. Sink compensation and token selection share the same layer states and attention scores but operate on separately defined token subsets. The background summary is injected into BOS with fusion strength $\lambda=0.4$. The pruning-layer and Sink-position ablations modify only the factor under study while preserving the remaining configuration. The full-token Sink experiment instead retains all visual tokens and uses a separate 25\% Top-$K$ budget for constructing the low-score pooling set.

We follow the official metrics for all four benchmarks. DriveLMM-o1 responses are evaluated using GPT-5.4 mini, and the NuInstruct aggregate is computed as $(\mathrm{Accuracy}+\mathrm{mAP}+\mathrm{BLEU}-\mathrm{MAE})/4$.

\end{document}